\pdfoutput=1
\documentclass[conference]{IEEEtran}
\usepackage{multirow,cite,amsmath,amssymb,graphicx,booktabs,tabularx,array,xcolor,tikz,url}
\usepackage[hidelinks]{hyperref}
\usetikzlibrary{positioning,arrows.meta,calc}
\definecolor{human}{HTML}{F47230}\definecolor{model}{HTML}{257DE0}\definecolor{code}{HTML}{6B7280}
\newcolumntype{L}[1]{>{\raggedright\arraybackslash}p{#1}}
\newcommand{\dg}{^\circ}
\begin{document}

\title{COLD: \textbf{C}orrecting \textbf{O}pen-\textbf{L}oop \textbf{D}exterous Trajectories from Reinforcement Learning with LLMs and Human Feedback}

\author{\IEEEauthorblockN{Xing Liu\textsuperscript{1}, Jun Wan\textsuperscript{1}, Haochen Liu\textsuperscript{1}, Zhenyu Zou\textsuperscript{1}, and Yunlong Dong\textsuperscript{2,*}}
\IEEEauthorblockA{\textsuperscript{1}Huazhong University of Science and Technology, Wuhan, China\qquad\textsuperscript{2}Principia AI, Nantong, China\\
\textsuperscript{*}Corresponding author: yunlongdong@outlook.com\qquad Project page: \href{https://prevalenter.github.io/COLD/}{\textcolor{blue!70!black}{prevalenter.github.io/COLD}}}}

\makeatletter
\let\titleonly\@maketitle
\def\@maketitle{\titleonly\vspace{.5\baselineskip}\begin{minipage}{\textwidth}\def\@captype{figure}\setcounter{figure}{0}%
\centering
\setlength{\tabcolsep}{1pt}\footnotesize
\begin{tabular}{@{}c@{\hspace{2pt}}ccccc@{}}
\rotatebox{90}{\hspace{6mm}Simulation}&\includegraphics[width=.19\textwidth]{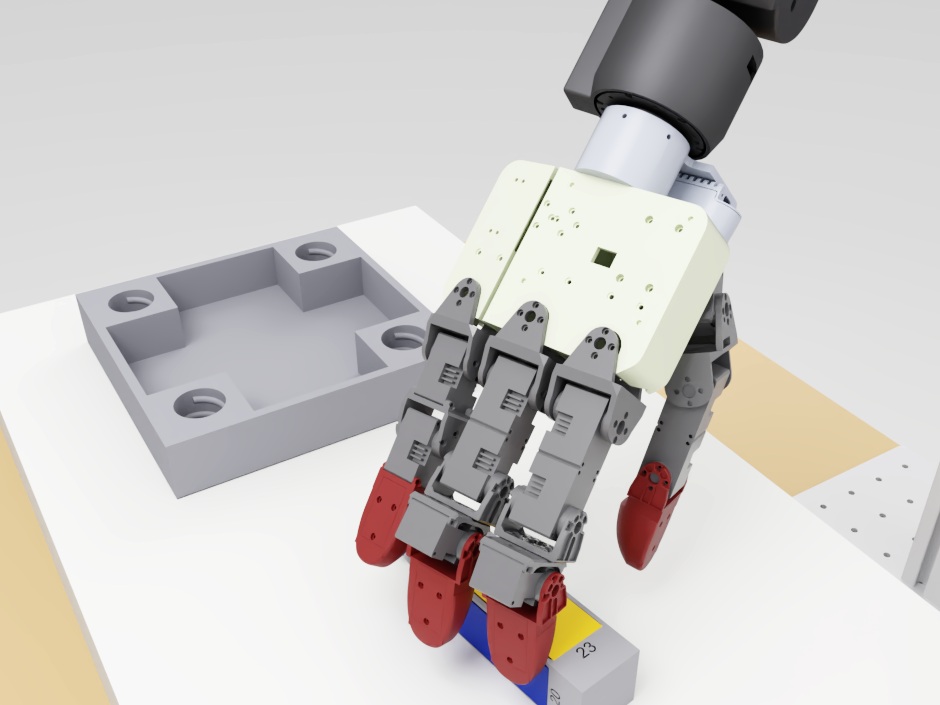}&\includegraphics[width=.19\textwidth]{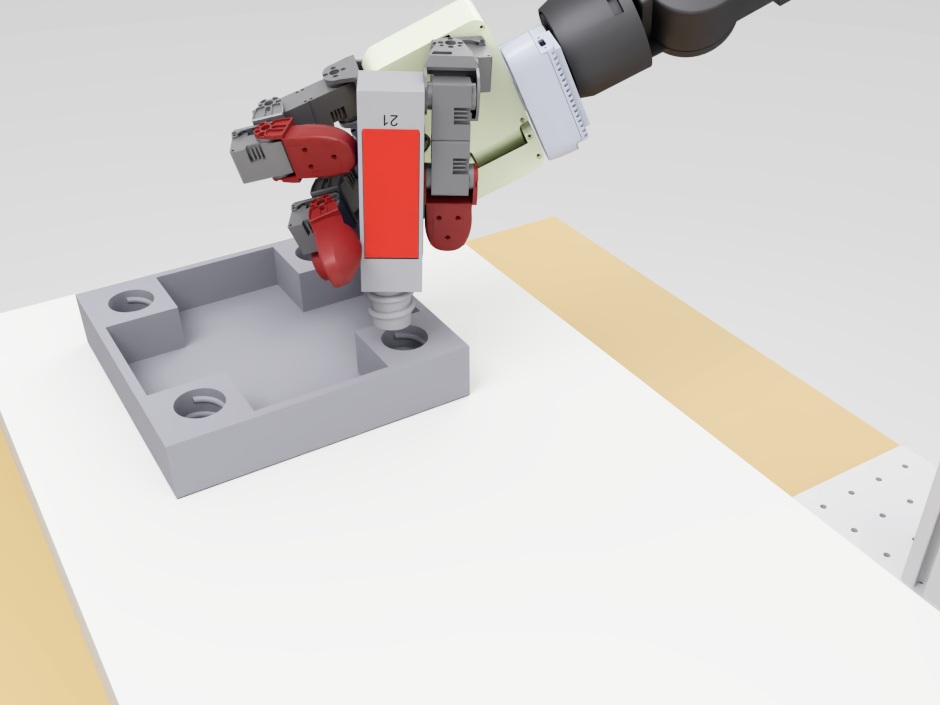}&\includegraphics[width=.19\textwidth]{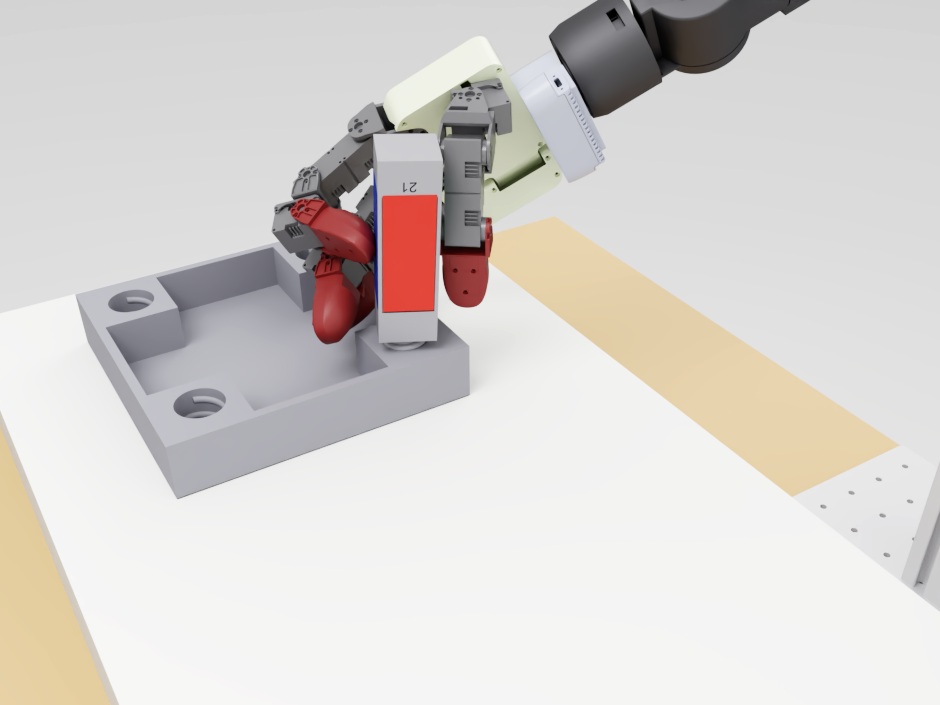}&\includegraphics[width=.19\textwidth]{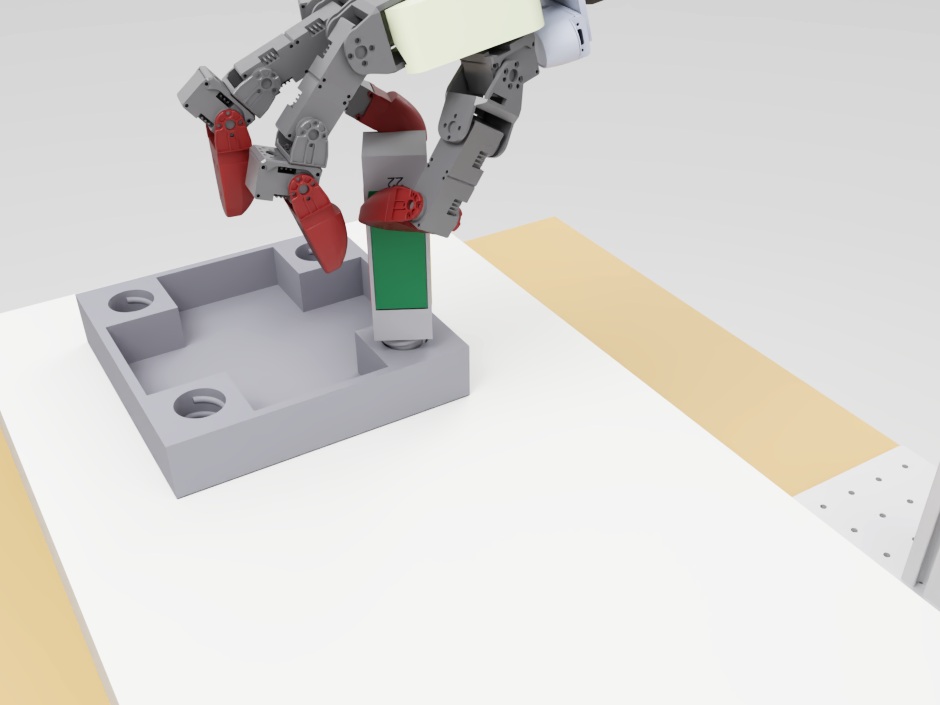}&\includegraphics[width=.19\textwidth]{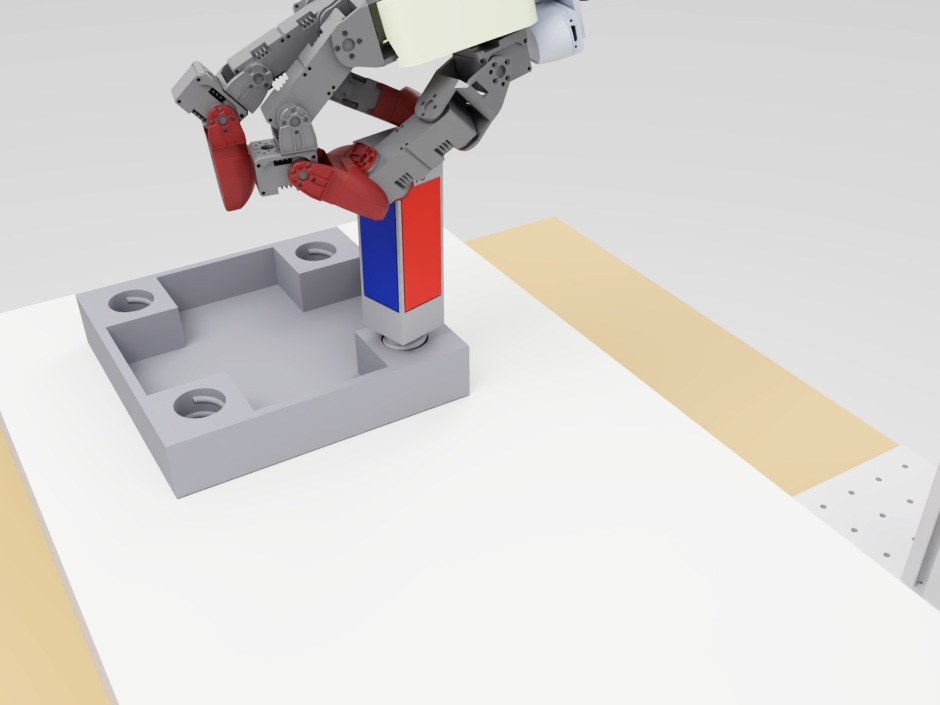}\\[-1pt]
\rotatebox{90}{\hspace{6mm}Real robot}&\includegraphics[width=.19\textwidth]{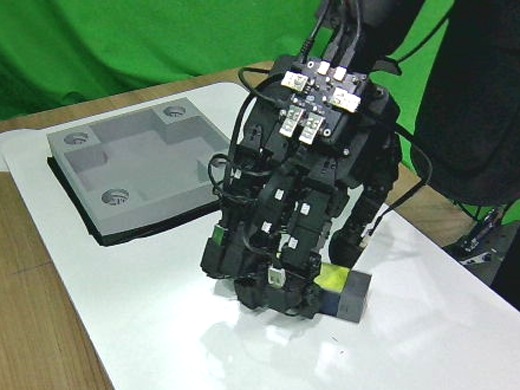}&\includegraphics[width=.19\textwidth]{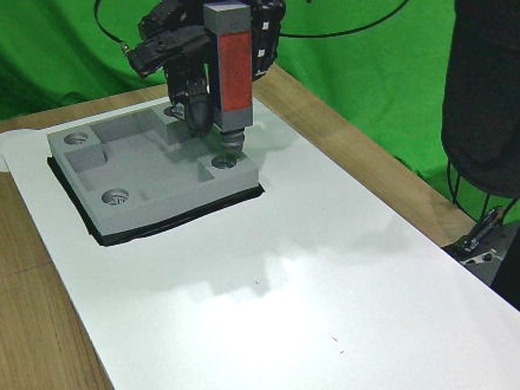}&\includegraphics[width=.19\textwidth]{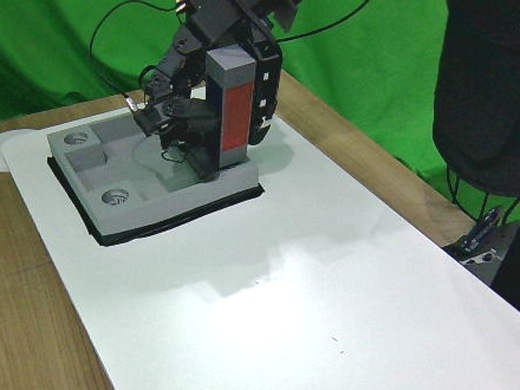}&\includegraphics[width=.19\textwidth]{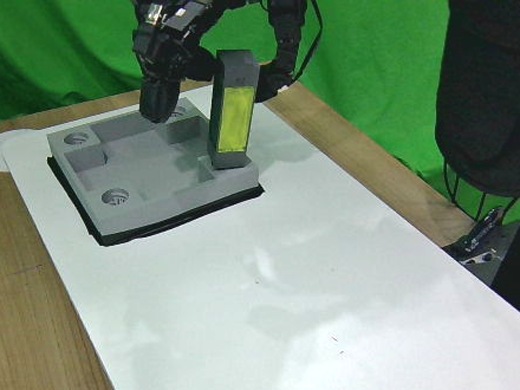}&\includegraphics[width=.19\textwidth]{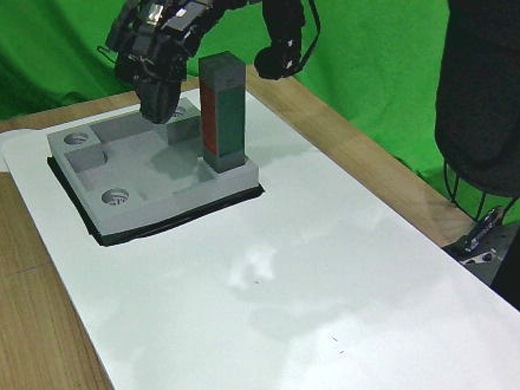}\\
&grasp&align&insert&twist&end
\end{tabular}
\caption{COLD bridges the sim-to-real gap of a long-horizon dexterous task. Top: the trajectory learned by RL in simulation. Replayed on a real robot, such trajectories fail because of small contact and alignment errors. Bottom: the real robot after COLD corrected the trajectory with an LLM and short human comments. The real motion now matches the simulation stage by stage, from the grasp to the tightened leg, without retraining the policy.}
\label{fig:teaser}
\end{minipage}\par}
\makeatother
\maketitle

\begin{abstract}
Dexterous trajectories learned by reinforcement learning in simulation often fail on the real robot because of small contact and alignment errors. They are easy to see but hard to turn into corrections of a high-dimensional joint trajectory. We present COLD, which corrects such trajectories with a large language model and human feedback, without retraining the policy. In each iteration, the robot replays the current trajectory open loop, and the operator says in one or two sentences what went wrong. The model analyzes the recorded video, point clouds, and joint data, finds the cause, and outputs a checked change of the trajectory. We demonstrate COLD on a long-horizon, contact-rich assembly task with a 7-DoF arm and a 16-DoF hand: the robot grasps a table leg, aligns and inserts it, releases and repositions the hand, and screws the leg in. Success is difficult because a small error in one stage can make all later stages fail. Seven edits, with a total of 40 real runs, extended the trajectory from grasping and carrying to the full 52\,s task. Within two of these edits, insertion improved from 0/5 to 3/3 runs. The robot first completed the whole task 2\,h\,24\,min after the first trial, turning the leg by about $460\dg$ and leaving it $3.6\dg$ from vertical. These results demonstrate the broad potential of large language models for solving the sim-to-real problem of reinforcement learning in long-horizon dexterous manipulation.
\end{abstract}


\section{Introduction}
\nocite{openai2018dexterous,handa2023dextreme,zhao2020survey,tobin2017domain,peng2018sim,he2025asap,jiang2024transic,ma2026transfer,liu2026dexanytwist,narang2022factory,tang2023industreal,lum2026play2perfect,heo2023furniturebench,hsieh2025dexscrew,johannink2018residual,bristow2006ilc,ahn2022saycan,liu2027llm,liang2022cap,yu2023l2r,ma2024eureka,kwon2024trajectory,ma2024dreureka,sharma2022correcting,maurya2025ovita,cui2023right,liu2023olaf,shi2024yell,zha2023droc,liu2023reflect,kumar2026aor,besl1992icp,gex2026,mittal2025isaaclab,schulman2017ppo}%
\begin{table*}[t]
\caption{How related approaches correct robot behavior. The entries describe the main setting of each paper.}
\label{tab:related}
\centering\footnotesize\setlength{\tabcolsep}{3pt}
\begin{tabular}{@{}lllll@{}}
\toprule
Approach & Starting point & Feedback & What is changed & Retraining\\
\midrule
Iterative learning control~\cite{bristow2006ilc} & Reference motion & Tracking error & Input signal & No\\
TRANSIC~\cite{jiang2024transic} & RL policy from simulation & Human intervention & Residual policy & Yes\\
ASAP~\cite{he2025asap} & RL policy from simulation & Real rollouts & Simulator, then policy & Yes\\
DrEureka~\cite{ma2024dreureka} & Task and simulator & Policy performance in simulation & Rewards, randomization & Yes\\
OLAF~\cite{liu2023olaf} & Learned policy & Verbal correction & Policy & Yes\\
OVITA~\cite{maurya2025ovita} & Given trajectory & Language instruction & Trajectory & No\\
Act-Observe-Rewrite~\cite{kumar2026aor} & LLM-written controller & Images of episodes & Controller code & No\\
\midrule
COLD, ours & RL trajectory from simulation & Short comments and RGB-D recordings & Trajectory, by checked edits & No\\
\bottomrule
\end{tabular}
\end{table*}
Reinforcement learning, or RL, in massively parallel simulation can produce long, contact-rich dexterous behavior~\cite{openai2018dexterous,handa2023dextreme}. Transfer to hardware remains the weak point, because contact, friction, compliance, and calibration are only approximated in simulation~\cite{zhao2020survey}. The usual remedies are to randomize the simulator~\cite{tobin2017domain,peng2018sim}, to align it with real data~\cite{he2025asap}, or to learn a correction from human intervention~\cite{jiang2024transic}. All of them need another round of training, a teleoperation setup, or both. The problem is harder for long-horizon tasks. To assemble a table leg, for example, a robot must grasp, align, and insert the leg, release it, reposition the hand, and screw the leg in. Errors carry over from one stage to the next, and an offset of a few millimeters can make the whole task fail.

A person who watches a failed run can often tell at once what went wrong. Turning this judgment into a correction of a high-dimensional trajectory, however, is slow work that requires locating the failure in the recordings, measuring it, and computing a new motion within the limits of the robot. Multimodal large language models, or LLMs, that can write and run code are now able to do much of this work, and can thus connect human judgment to precise trajectory changes.

\begin{figure*}[t]
\centering
\newcommand{\stage}[8]{%
 \begin{scope}\clip[rounded corners=1.6mm](#2,#3)rectangle(#4,#5);\fill[#7](#2,#3)rectangle(#4,#5);\fill[#1](#2,#5-#6)rectangle(#4,#5);\end{scope}%
 \draw[#1,line width=.8pt,rounded corners=1.6mm](#2,#3)rectangle(#4,#5);%
 \node[text=white,font=\footnotesize\bfseries,inner sep=0pt,text height=1.6ex,text depth=.45ex]at({(#2+#4)/2},{#5-#6/2}){#8};}
\begin{tikzpicture}[x=1mm,y=1mm,font=\footnotesize,>={Stealth[length=2.8mm]},
 flow/.style={-{Triangle[length=2.6mm,width=2.8mm]},line width=1.3pt,draw=black!65},
 loop/.style={-{Triangle[length=2.8mm,width=3.2mm]},line width=1.5pt,draw=model!85},
 pic/.style={inner sep=0},lab/.style={align=center,inner sep=0pt},
 say/.style={draw=#1!80,fill=white,rounded corners=1.5mm,align=center,font=\scriptsize,inner sep=1mm,text width=20mm},
 person/.pic={\fill[human!85](0,1.9)circle(1.25)(-2.2,-2.3)arc(180:0:2.2 and 2.7)--cycle;},
 llm/.pic={\draw[model,line width=.9pt](0,1.9)--(0,2.8);\fill[model](0,3.1)circle(.55)(-2.9,-.9)rectangle(-2.3,.7)(2.3,-.9)rectangle(2.9,.7);\fill[model,rounded corners=.8mm](-2.1,-2.1)rectangle(2.1,1.9);\fill[white](-.85,.4)circle(.45)(.85,.4)circle(.45);\draw[white,line width=.8pt](-.8,-1)--(.8,-1);}]
\stage{code}{0}{31}{39}{84}{6}{white}{Parallel RL training}
\node[pic]at(19.5,57){\includegraphics[width=36mm]{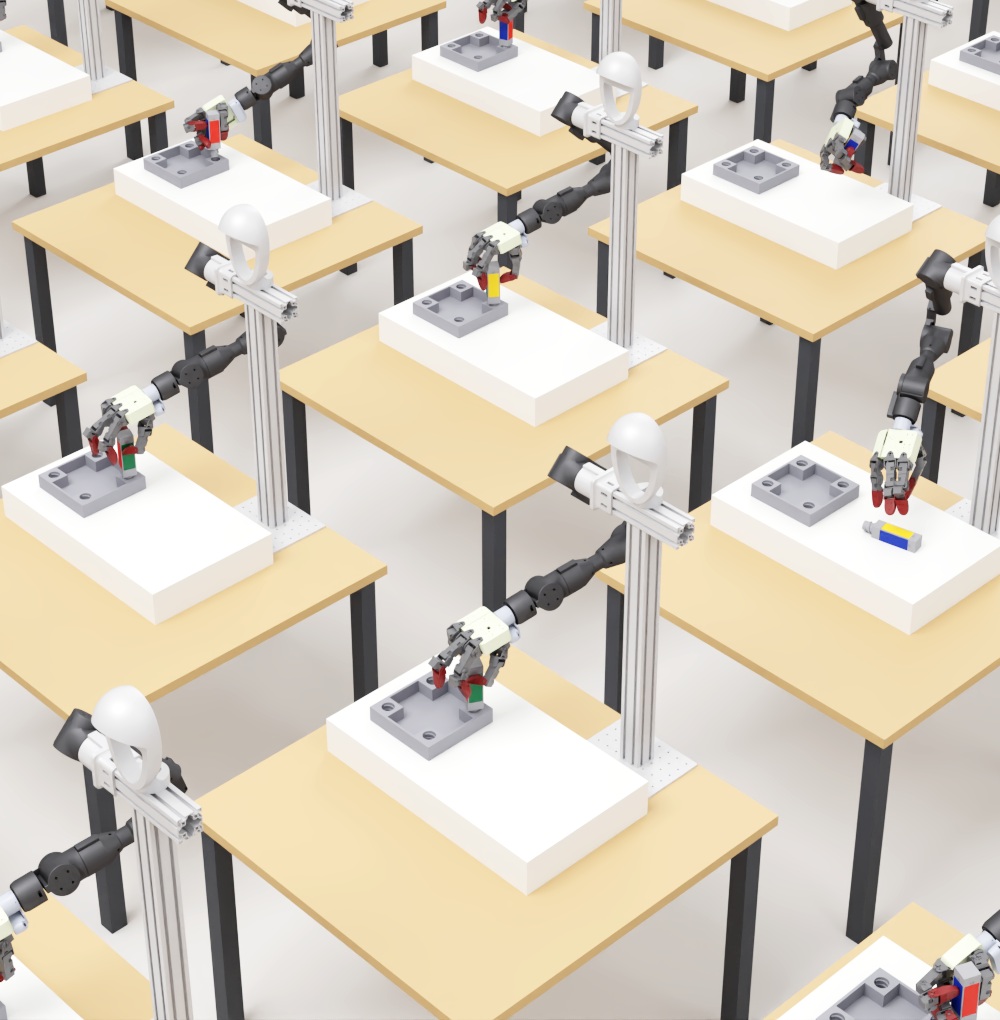}};
\node[lab]at(19.5,34.6){4096 simulated robots};
\stage{code}{0}{0}{39}{23}{6}{white}{Policy}
\foreach \y in {4.5,8.5,12.5}{\foreach \z in {2.8,6.6,10.4,14.2}{\draw[black!35,line width=.4pt](8.5,\y)--(19.5,\z);\draw[black!35,line width=.4pt](30.5,\y)--(19.5,\z);}}
\foreach \y in {4.5,8.5,12.5}{\fill[code](8.5,\y)circle(1.3);\fill[human](30.5,\y)circle(1.3);}
\foreach \z in {2.8,6.6,10.4,14.2}{\fill[model](19.5,\z)circle(1.3);}
\stage{code}{47.5}{0}{78}{84}{6}{white}{Trajectory $\tau_0$}
\node[pic]at(64.2,68.2){\includegraphics[width=25mm]{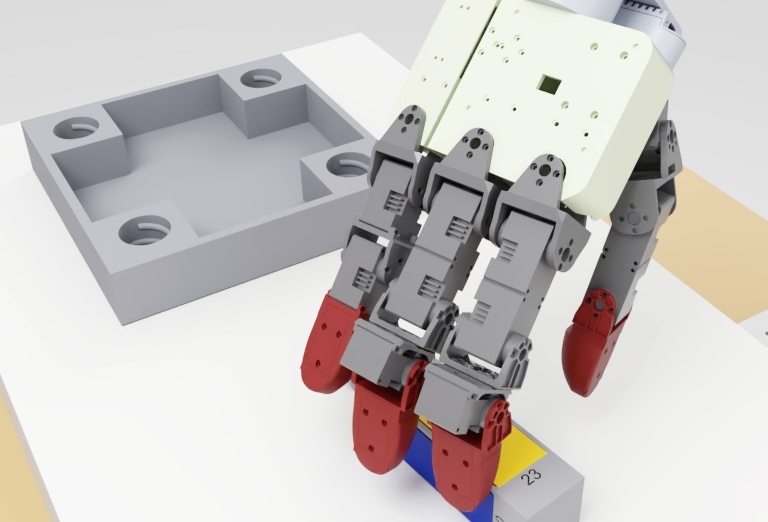}};
\node[pic]at(64.2,50.4){\includegraphics[width=25mm]{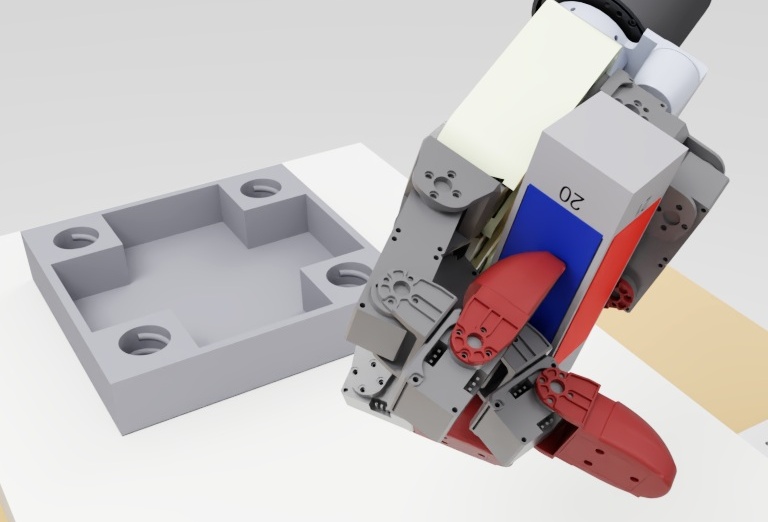}};
\node[pic]at(64.2,32.6){\includegraphics[width=25mm]{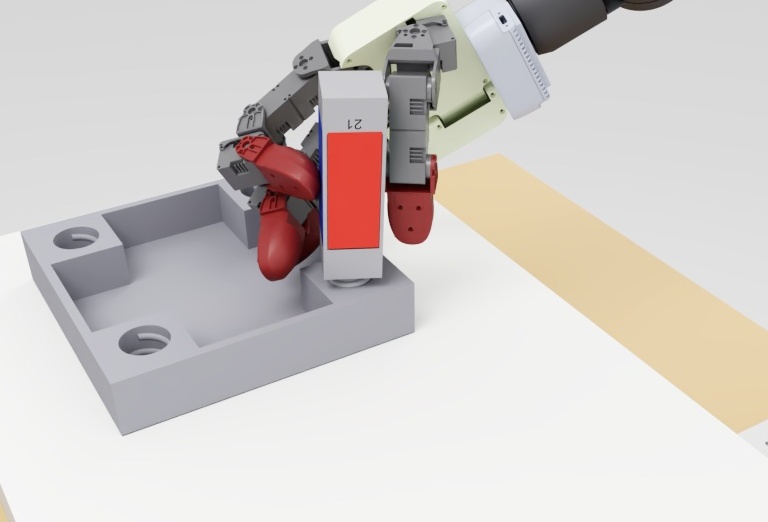}};
\node[pic]at(64.2,14.8){\includegraphics[width=25mm]{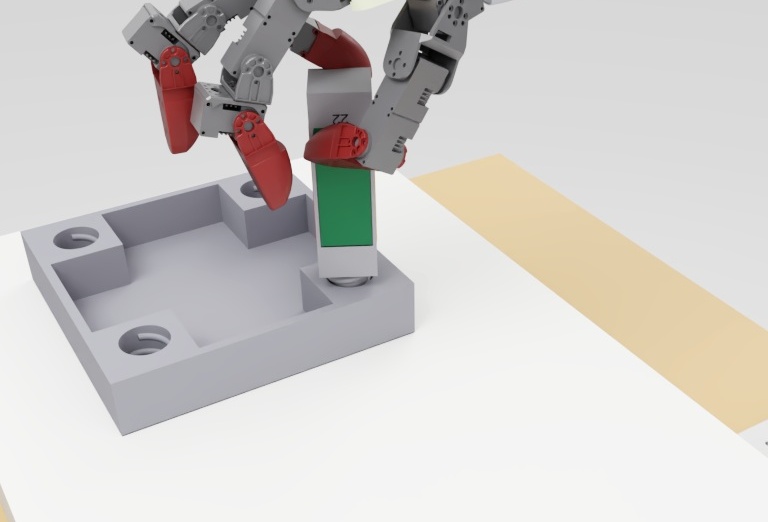}};
\draw[flow,line width=.9pt,draw=black!55](49.6,76.7)--(49.6,6.3);
\node[lab,font=\scriptsize]at(64.2,3.4){time $\downarrow$};
\stage{model}{84}{0}{178}{84}{6}{model!6}{Correction loop}
\stage{code}{86.5}{46}{121.5}{75.5}{5}{white}{Trajectory $\tau_k$}
\node[pic]at(95.9,64.2){\includegraphics[width=15.4mm]{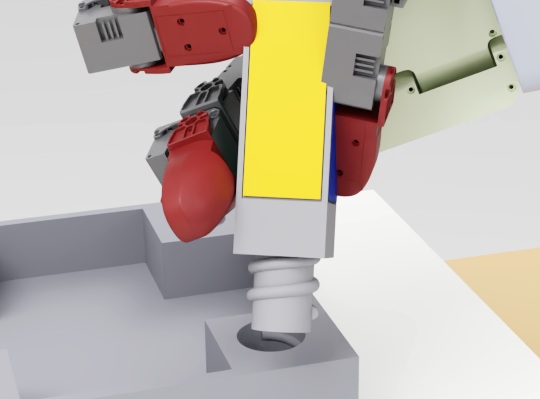}};
\node[pic]at(112.1,64.2){\includegraphics[width=15.4mm]{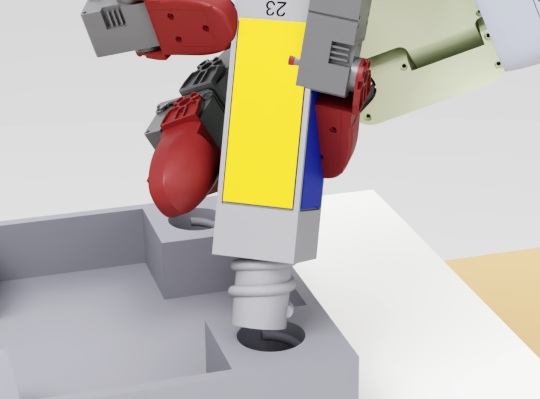}};
\node[pic]at(95.9,52.4){\includegraphics[width=15.4mm]{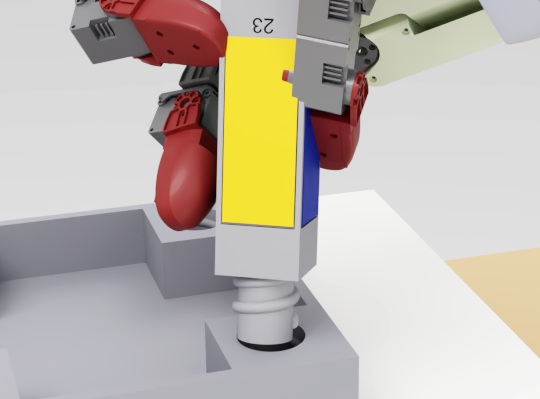}};
\node[pic]at(112.1,52.4){\includegraphics[width=15.4mm]{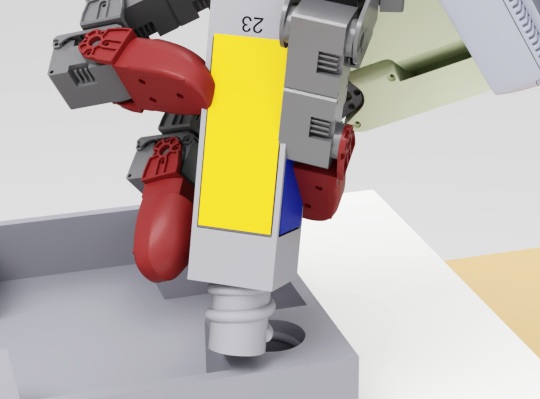}};
\stage{human}{139}{46}{175.5}{75.5}{5}{white}{Run on the robot}
\node[pic]at(157.25,60.1){\includegraphics[width=28.5mm]{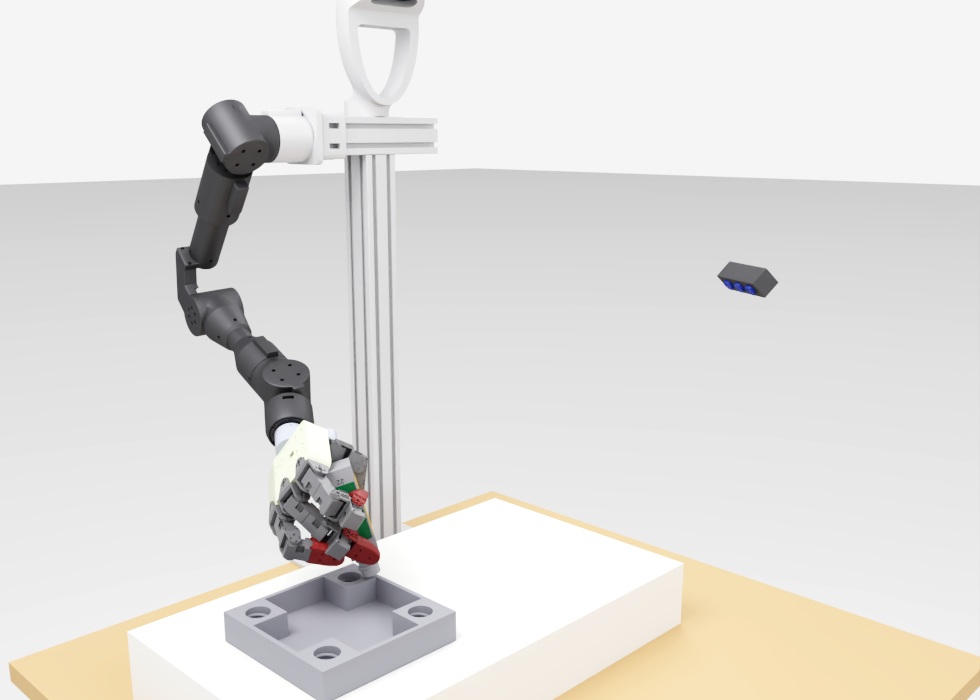}};
\node[lab,text=human!90!black,font=\footnotesize\bfseries]at(157.25,48.4){3--5 runs};
\draw[draw=human,line width=.8pt,fill=white,rounded corners=1.6mm](131,25.8)rectangle(168,37.8);
\pic at(136,32.4){person};\node[lab,text=human!90!black,font=\scriptsize\bfseries]at(136,27.9){Human};
\node[lab,font=\scriptsize]at(154,31.8){``It misses the hole.\\Align it, then insert.''};
\stage{code}{131}{2.5}{175.5}{22.5}{5}{white}{Real-robot data}
\node[pic]at(142.5,11.6){\includegraphics[width=19.6mm]{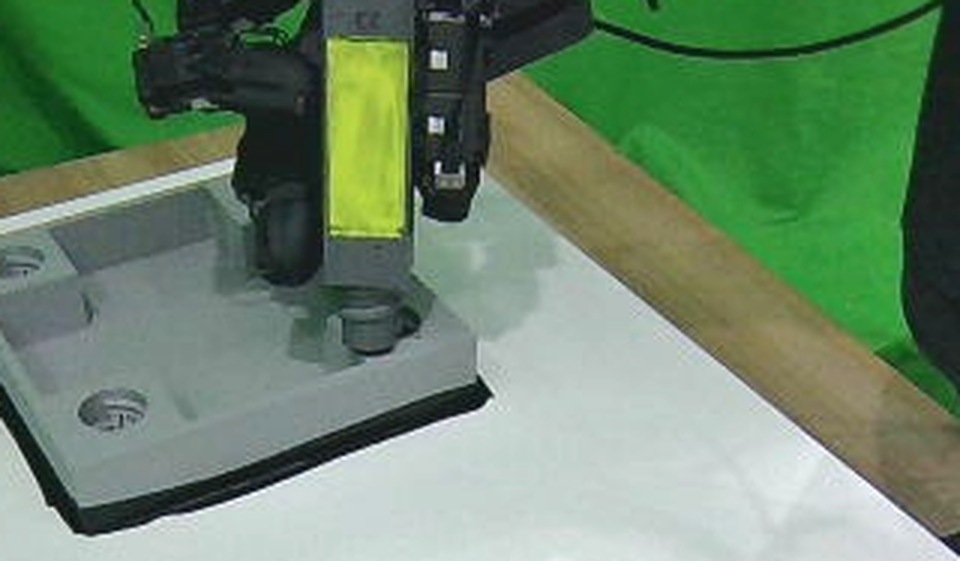}};\node[pic]at(164,11.6){\includegraphics[width=19.6mm]{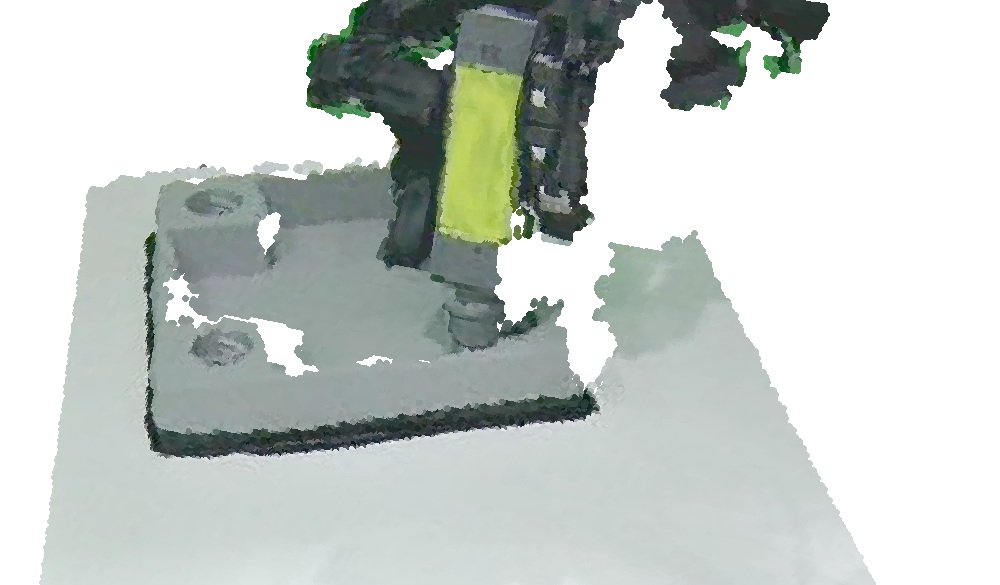}};
\node[lab,font=\scriptsize]at(142.5,4.1){video};\node[lab,font=\scriptsize]at(164,4.1){point cloud};
\stage{model}{86.5}{2.5}{121.5}{35}{5}{white}{LLM + analysis tools}
\begin{scope}[shift={(93.3,20.5)},scale=1.75,transform shape]\pic{llm};\end{scope}
\node[pic]at(110,20.4){\includegraphics[width=20.5mm]{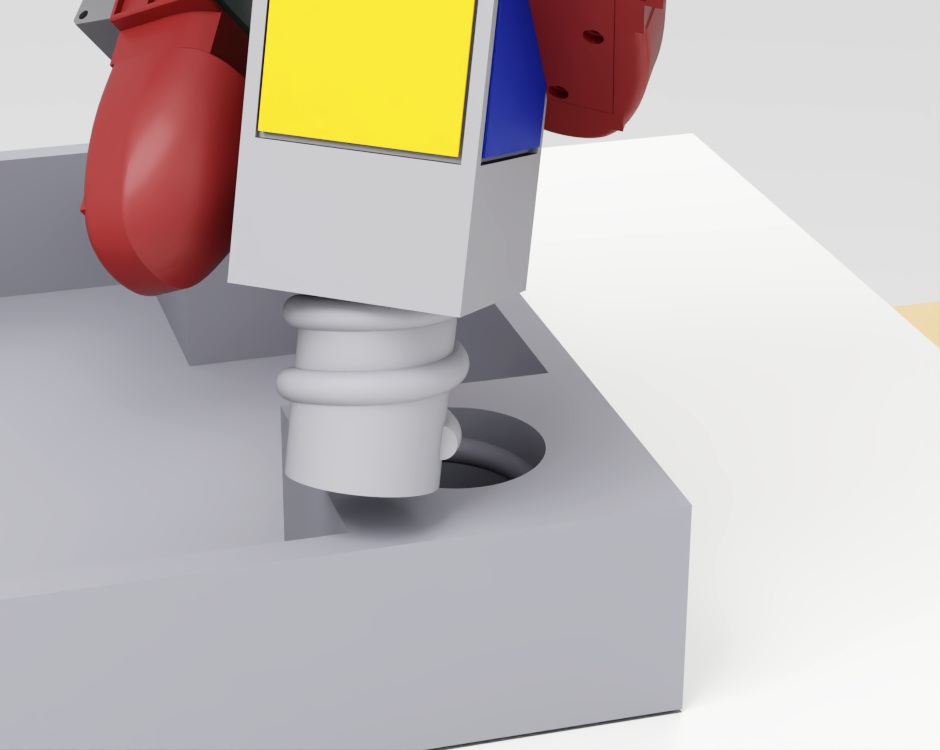}};
\draw[white,line width=1.8pt](110.2,17.2)ellipse(5.2 and 3.4);\draw[human,line width=.9pt](110.2,17.2)ellipse(5.2 and 3.4);
\node[fill=white,rounded corners=.6mm,inner sep=.7mm,font=\scriptsize,text=human!90!black]at(114.6,26){25\,mm off};
\node[lab,font=\scriptsize]at(104,7.3){pose fitting $\cdot$ clearance\\inverse kinematics $\cdot$ limits};
\draw[loop](122,61)--node[above=.8mm,lab]{execute}(138.5,61);
\draw[loop](150,45.6)--node[right=1mm,lab,font=\scriptsize]{observe}(150,38.3);\draw[loop](171.9,45.6)--node[right=.8mm,lab,font=\scriptsize,rotate=-90,anchor=south]{record}(171.9,23);
\draw[loop,draw=human!85](130.6,31)--(122,31);\draw[loop](130.6,12)--(122,12);
\draw[loop](94,35.4)--(94,45.5);
\node[lab,anchor=west,text=model!80!black]at(96.6,42.8){$\boldsymbol{\Delta\tau_k}$};
\node[lab,anchor=west]at(96.6,38.3){$\tau_{k+1}=\tau_k\oplus\Delta\tau_k$};
\node[lab,font=\scriptsize]at(43.2,11.2){rollout};
\draw[flow](19.5,30.6)--(19.5,23.5);\draw[flow](39.4,8.5)--(47,8.5);\draw[flow](78.4,61)--(86,61);
\end{tikzpicture}
\caption{Overview of COLD. Left: RL in simulation gives a policy, and one rollout gives the source trajectory $\tau_0$. Right: the LLM corrects the trajectory from human comments and real-robot data until the task succeeds. The example is the failed insertion of $v_2$, rendered at measured poses with a shortened comment. The training image is an illustration.}
\label{fig:loop}
\end{figure*}

We present COLD, short for Correcting Open-Loop Dexterous trajectories, which corrects RL trajectories with an LLM and human feedback, as shown in Fig.~\ref{fig:loop}. It corrects a learned trajectory instead of learning a new one: the RL policy stays fixed, and its trajectory is treated as an editable program that the robot replays open loop. Feedback enters between the runs. After each batch of real runs, the operator gives a short spoken comment. The LLM then inspects the recordings, writes its own measurement scripts, explains the failure, and outputs an edit in a small, checked vocabulary. The operator runs the new version.

With a 7-DoF arm and a 16-DoF hand, COLD completes the full 52\,s table-leg assembly on the real robot, as Fig.~\ref{fig:teaser} shows. Two edits improved insertion from 0/5 to 3/3 runs, without any retraining of the policy. Our contributions are:
\begin{itemize}
\item COLD, a sim-to-real method in which an LLM corrects RL trajectories from short human comments and real-robot recordings, without retraining and without teleoperation; and
\item a real-robot validation that shows the feasibility and the promise of this approach on a long-horizon, contact-rich assembly task: the full task was first completed within two and a half hours and seven iterations, each based on only three to five analyzed real runs.
\end{itemize}

\section{Related Work}
\subsection{Sim-to-Real Transfer for Dexterous Assembly}
Domain and dynamics randomization train policies that tolerate a range of simulators~\cite{tobin2017domain,peng2018sim}, and they underlie well-known results on in-hand manipulation~\cite{openai2018dexterous,handa2023dextreme}. A recent survey~\cite{ma2026transfer} groups transfer for dexterous manipulation by environment, embodiment, object, and skill, and names human-in-the-loop learning as an open direction. DexAnyTwist~\cite{liu2026dexanytwist} adds system identification of the hybrid contact dynamics to transfer twisting to a real hand. For assembly, faster contact simulation~\cite{narang2022factory} and a dedicated transfer method~\cite{tang2023industreal} have brought tight insertions to real robots. Play2Perfect~\cite{lum2026play2perfect} pretrains a dexterous policy through play and finetunes it for insertion and screwing; our task geometry is derived from its screwing task, which in turn follows FurnitureBench~\cite{heo2023furniturebench}. DexScrew~\cite{hsieh2025dexscrew} also accepts that the simulation of screwing is imperfect and adds real data. We share this premise but add no training step after simulation.

\subsection{Correcting Behavior on the Real System}
Residual RL learns an additive correction on hardware~\cite{johannink2018residual}. TRANSIC~\cite{jiang2024transic} learns a residual policy from human interventions through teleoperation. ASAP~\cite{he2025asap} uses real rollouts to align the simulator before finetuning. Iterative learning control~\cite{bristow2006ilc} improves a repeated motion from the error of earlier trials and is the closest classical relative of our loop. It needs a reference signal and a tracking error, however. Here the error is not given: deciding \emph{what} went wrong is the main part of the work.

\subsection{Language Models and Language Corrections}
LLMs have been used to select skills~\cite{ahn2022saycan}, plan sequences of policies for in-hand reorientation~\cite{liu2027llm}, write policy code~\cite{liang2022cap}, define rewards~\cite{yu2023l2r,ma2024eureka}, and generate or complete trajectories directly~\cite{kwon2024trajectory}. DrEureka~\cite{ma2024dreureka} uses an LLM for sim-to-real transfer by designing rewards and randomization ranges; the correction is made before deployment and requires training. Language corrections can modify plans and trajectories~\cite{sharma2022correcting,maurya2025ovita}, steer a robot through shared autonomy~\cite{cui2023right}, update a policy~\cite{liu2023olaf,shi2024yell}, or be stored and reused~\cite{zha2023droc}. In most of these works the instruction specifies the desired change. In ours it often names only a symptom, and the model must find the cause in the recordings. REFLECT~\cite{liu2023reflect} uses LLMs to explain failures from robot experience, and Act-Observe-Rewrite~\cite{kumar2026aor} lets a multimodal coding agent rewrite controller code between episodes. Table~\ref{tab:related} compares the closest approaches. We differ in starting from an RL trajectory for a high-DoF hand, in keeping a person in the loop, and in restricting the model to checked trajectory edits.

\section{Method}
\subsection{Problem Formulation}\label{sec:problem}
We consider a long-horizon manipulation task that is first learned in simulation. The task is modeled as a partially observable Markov decision process with simulated dynamics $P_{\mathrm{sim}}$. At step $t$, the policy $\pi$ receives an observation $o_t$ of the robot and the object and outputs joint targets $q_t$ for the arm and the hand. RL finds the policy that maximizes the expected discounted reward,
\begin{equation}
\pi=\arg\max_{\pi'}\;\mathbb{E}_{\pi',P_{\mathrm{sim}}}\Big[\sum_{t}\gamma^t r_t\Big].
\end{equation}
In our case the task is divided into stages with one policy each, and $\pi$ denotes the policies run in sequence. One successful rollout of $\pi$ gives the source trajectory
\begin{equation}
\tau_0=(q_0,\dots,q_T),\qquad q_t=(q^{\mathrm{arm}}_t,q^{\mathrm{hand}}_t)\in\mathbb{R}^{7+16},
\end{equation}
sampled at 30\,Hz. The robot replays it open loop. Every run thus repeats the same commands, so a failure can be attributed to a moment in the motion, and a correction can be checked before it is executed.

The difficulty is that the real dynamics $P_{\mathrm{real}}$ differ from $P_{\mathrm{sim}}$ and are unknown, so a trajectory that succeeds in simulation can fail on the robot. The difficulty grows with the length of the task. Let $p_n$ be the probability that stage $n$ succeeds after all earlier stages have succeeded. The whole task of $N$ stages then succeeds with probability $\prod_{n=1}^{N}p_n$, and a single unreliable stage is enough to make it fail.

The core problem of this paper is therefore how to correct the trajectory so that the whole task succeeds on the real robot, with few real runs and without retraining $\pi$:
\begin{equation}
\max_{\tau\in\mathcal{C}}\;\Pr\big(\text{success}\mid\tau,P_{\mathrm{real}}\big),
\end{equation}
where $\mathcal{C}$ is the set of trajectories that satisfy the joint, speed, and clearance limits of Section~\ref{sec:hardware}. This objective cannot be optimized directly, because the robot provides neither a reward nor a gradient, and every run takes time. What is available after running $\tau_k$ is the recorded data $\mathcal{D}_k$ and a short comment $\ell_k$ from a person who watched. We let an LLM turn both into a change of the trajectory:
\begin{equation}
\Delta\tau_k=\mathrm{LLM}(\tau_k,\mathcal{D}_k,\ell_k),\qquad \tau_{k+1}=\tau_k\oplus\Delta\tau_k\in\mathcal{C}.
\end{equation}
We write $\oplus$ instead of a plain sum because a change can also append or retime a segment.

\subsection{The Correction Loop}
Fig.~\ref{fig:loop} shows how COLD solves this problem. The left part runs only once: parallel training gives the policy $\pi$, and one rollout gives $\tau_0$. The right part is the correction loop. It starts with the execution of $\tau_k$, which is repeated several times before anything is changed. The commands are identical in every run, but the outcome is not, because the initial pose of the object and the contacts vary slightly. For example, $v_3$ inserted the leg in two of four runs. A change based on a single run may therefore correct a random deviation instead of a systematic error. More runs reduce this risk but cost time on the robot. We found three to five runs per iteration to be a good compromise, since they already show which errors repeat.

The input of the LLM consists of the current trajectory $\tau_k$, the human comment $\ell_k$, and the recorded data $\mathcal{D}_k$ of these runs. The comment says in everyday language what went wrong, and it can also contain a wish or a hint on method. The data contain the RGB-D video stream, commanded and measured joint angles, and motor currents, all with a common clock. The color images show what happened, and the depth images give a point cloud of the visible scene in every frame. The two sources complement each other. The comment tells the LLM which failure matters, and the data show when it happens, how large it is, and what causes it. To find the cause, the LLM writes its own analysis tools. It inspects key frames of the video, fits the pose of the leg to the point cloud, aligns the hand model with it by iterative closest point registration~\cite{besl1992icp}, and computes the clearance between the fingers and the leg.

The output of the LLM is the change $\Delta\tau_k$, together with a written reason. It is added to the current trajectory to give $\tau_{k+1}=\tau_k\oplus\Delta\tau_k$, so the parts that already work can be kept. A program checks whether $\tau_{k+1}$ lies in $\mathcal{C}$. If it does not, the program reports the violated limit and the LLM revises the change. Otherwise the robot executes $\tau_{k+1}$, again three to five times, and the loop repeats until the whole task succeeds.

\subsection{From Comment to Trajectory Change}\label{sec:edits}
The example in Fig.~\ref{fig:loop} shows how a comment becomes a change. The operator saw that the leg missed the hole. The LLM measured in the point clouds that the thread end came down 12 to 25\,mm beside the hole, and it found two causes: the trajectory had been cut while the arm was still moving, and a late finger motion let the leg slip in the hand. The change therefore freezes the fingers before the slip and replaces the rest of the motion by one smooth carry to a point above the hole, followed by a straight descent. In the next version the thread end entered the hole in all four runs.

Free changes of all $23T$ numbers would be hard to check and to discuss. The LLM therefore composes $\Delta\tau_k$ from the small set of operations in Table~\ref{tab:edits}, and it added an operation when a diagnosis called for one.
\begin{table}[t]
\caption{Edit vocabulary.}
\label{tab:edits}
\centering\footnotesize\setlength{\tabcolsep}{4pt}
\begin{tabular}{@{}lL{64mm}@{}}
\toprule
Operation & Effect\\
\midrule
Offset & Smooth offset of finger joints or wrist pose in a time window\\
Timing & Hold a pose or slow down a segment\\
Extend & Append wrist motions with a fixed grasp\\
Carry & Freeze the fingers at $t_c$, move the held object above the hole, then straight down\\
Release & Open the fingers through given poses, back off, rise, go to a new wrist pose\\
Twist & Play RL finger motion with the arm fixed; optionally repeat a cycle, park a finger, or shift a contact\\
\bottomrule
\end{tabular}
\end{table}

The carry of the example is computed from the measured grasp. Let $a$ and $p$ be the leg axis and thread end in the wrist frame, fitted to the point cloud while the grasp is stable. The wrist rotation $R^\star$ is the smallest rotation from the current one that makes $R^\star a$ vertical, up to a free yaw $\psi$. The wrist position follows from the hole position $h$ and hover height $\delta$:
\begin{equation}
x^\star = h+\delta\,\hat z-R_z(\psi)R^\star p .
\end{equation}
Inverse kinematics gives the joint angles for this pose, and the arm moves there on a smooth path that starts with its current velocity and ends at rest.

\section{Experiments}
\begin{figure}[t]
\centering
\begin{tikzpicture}
\node[inner sep=0,anchor=south west](i){\includegraphics[width=.85\linewidth]{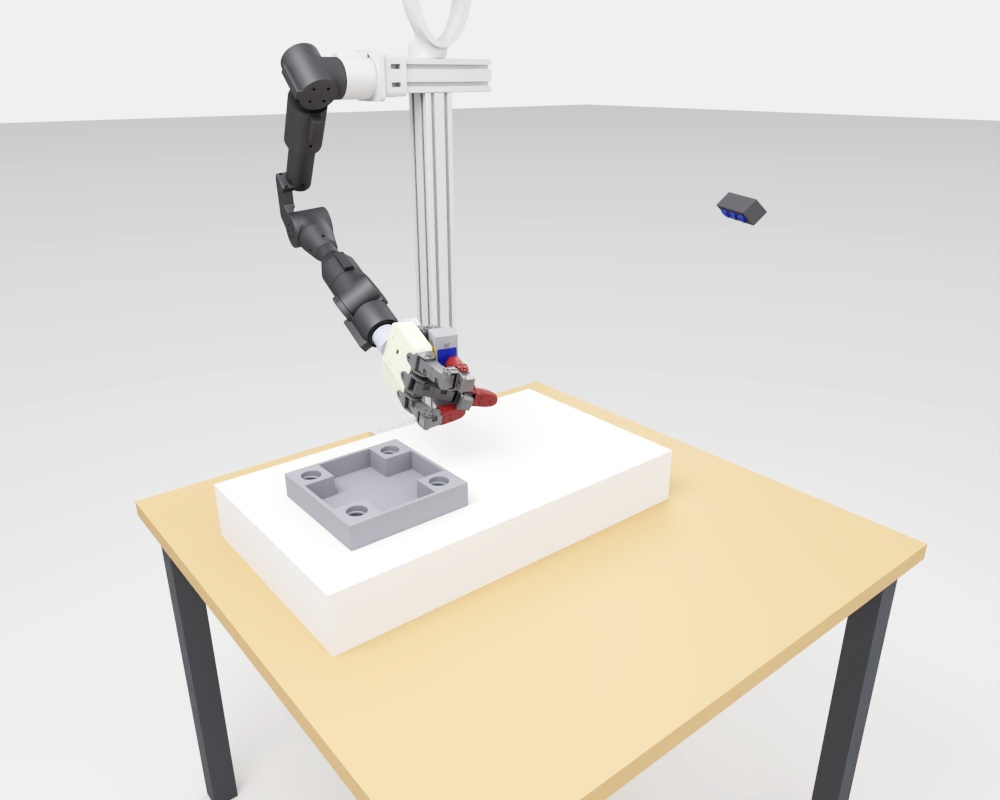}};
\begin{scope}[x={(i.south east)},y={(i.north west)},font=\scriptsize,l/.style={draw=black!60,line width=.6pt}]
\draw[l](.31,.70)--(.25,.67)node[left]{7-DoF arm};
\draw[l](.49,.50)--(.60,.57)node[right]{GX4M hand};
\draw[l](.30,.39)--(.25,.44)node[left]{table part};
\draw[l](.74,.72)--(.78,.79)node[above]{RGB-D camera};
\end{scope}
\end{tikzpicture}
\caption{Rendering of the setup: robot model, printed parts, and camera at their calibrated poses, with the table and platform of the simulation.}
\label{fig:setup}
\end{figure}
\subsection{Experimental Setup}\label{sec:hardware}
\begin{table*}[t]
\caption{Key iterations. Each trajectory $v_k$ was made in response to the comment in its row. Comments are shortened and translated.}
\label{tab:versions}
\centering\footnotesize
\setlength{\tabcolsep}{5pt}
\begin{tabular}{@{}cL{38mm}L{42mm}L{42mm}L{36mm}@{}}
\toprule
 & Operator comment & LLM diagnosis & Edit & Outcome on the robot\\
\midrule
$v_2$ & Check whether it aligns with the hole, and add the insertion. & Only the tilt of the leg is wrong & Turn the leg upright, then lower it & Inserted 0/5; leg off by 12--25\,mm\\\addlinespace[2pt]
$v_3$ & It misses the hole and shakes on arrival. Maybe use the point cloud. & Trajectory was cut while moving; late finger motion lets the leg slip & Freeze the fingers earlier; one smooth carry above the hole & Inserted 2/4\\\addlinespace[2pt]
$v_4$ & Insertion looks fine. Add the release and the approach for screwing. & Hole target slightly off; descent too short & Shift the target, go 6\,mm deeper; add the release & Inserted 3/3; hand drags the leg while leaving\\\addlinespace[2pt]
$v_5$ & The middle finger hits the leg. Add about 10\,s of twisting. & Palm, thumb base, and fingers touch the leg during the rise & Back off before rising; add the RL finger motion for twisting & Leg turns up to $171\dg$; falls out in 1/4\\\addlinespace[2pt]
$v_7$ & The middle finger still knocks the leg over. Twist for 20\,s. & Curled middle fingertip drags the leg & Open index and middle finger first; back off farther, then rise & Complete in the one analyzed run; leg turns $458\dg$\\
\bottomrule
\end{tabular}
\end{table*}

\begin{figure*}[t]
\centering
\newcommand{\vv}[3]{\begin{minipage}{.192\textwidth}\centering#3\\[-1pt]{\footnotesize $v_#1$: #2}\end{minipage}}
\vv{2}{not inserted}{\includegraphics[width=\linewidth]{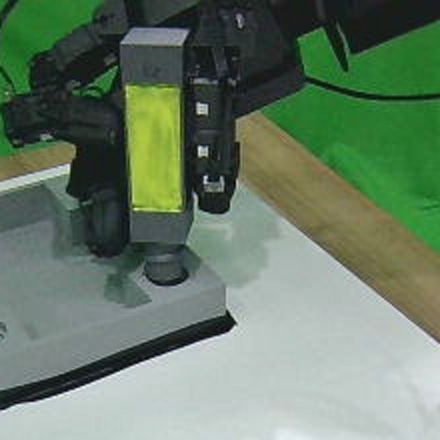}}\hfill\vv{3}{inserted}{\includegraphics[width=\linewidth]{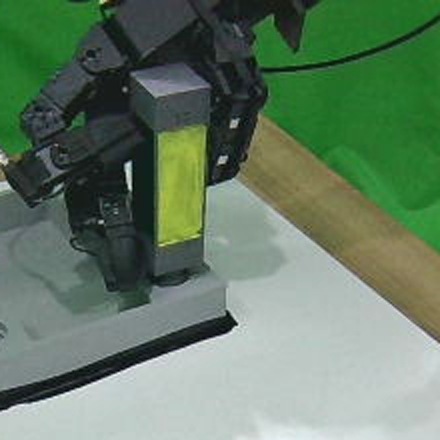}}\hfill\vv{4}{released}{\includegraphics[width=\linewidth]{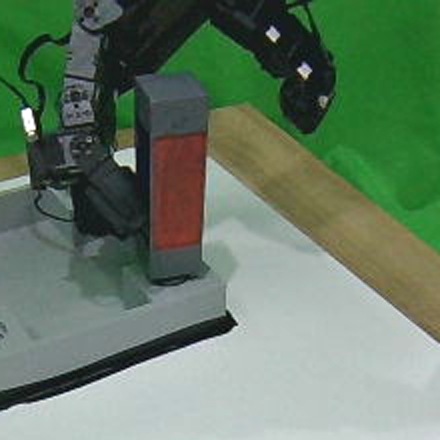}}\hfill\vv{5}{fell out}{\includegraphics[width=\linewidth]{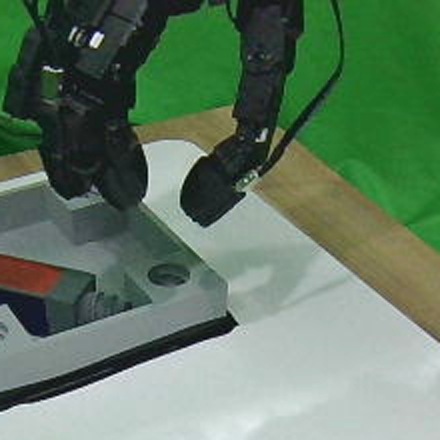}}\hfill\vv{7}{screwed in}{\includegraphics[width=\linewidth]{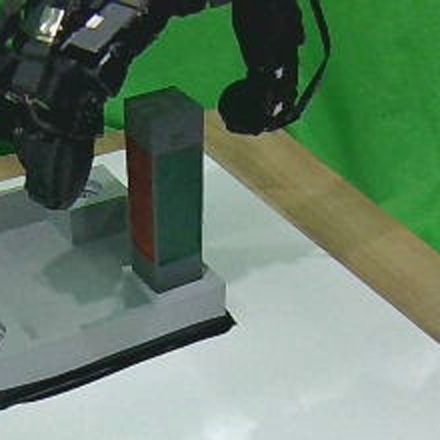}}
\caption{One selected moment from a run of each key iteration. For $v_5$ the worst of the four analyzed runs is shown, and for $v_7$ the complete one.}
\label{fig:versions}
\end{figure*}

\begin{figure*}[t]
\centering
\includegraphics[width=\textwidth]{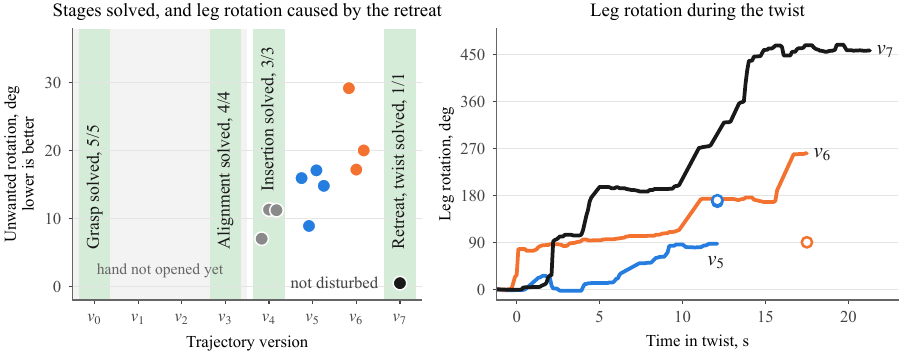}
\caption{Leg rotation measured from the depth images. Left: each dot is the rotation caused by the hand while it leaves the leg in one run, and green bands mark the version in which a stage first worked, with successful and analyzed runs. Right: rotation during the twist. The lines show the run with the least rotation for $v_5$, the run with the most for $v_6$, and the complete run for $v_7$. Open circles mark the final rotation of the other runs that completed the twist.}
\label{fig:rotation}
\end{figure*}

\begin{figure*}[t]
\centering

\begin{minipage}[c]{.735\textwidth}\centering\footnotesize\setlength{\tabcolsep}{1pt}
\begin{tabular}{@{}c@{\hspace{2pt}}cccc@{}}
&Real, 23.4\,s&22.4\,s&23.4\,s&25.0\,s\\
\rotatebox{90}{\hspace{11mm}$v_6$}&\includegraphics[width=.238\textwidth]{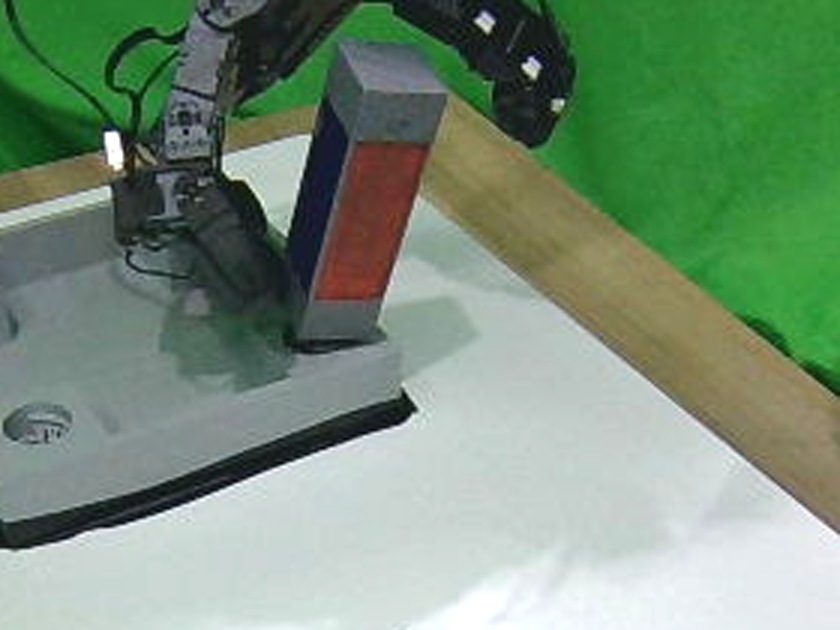}&\includegraphics[width=.238\textwidth]{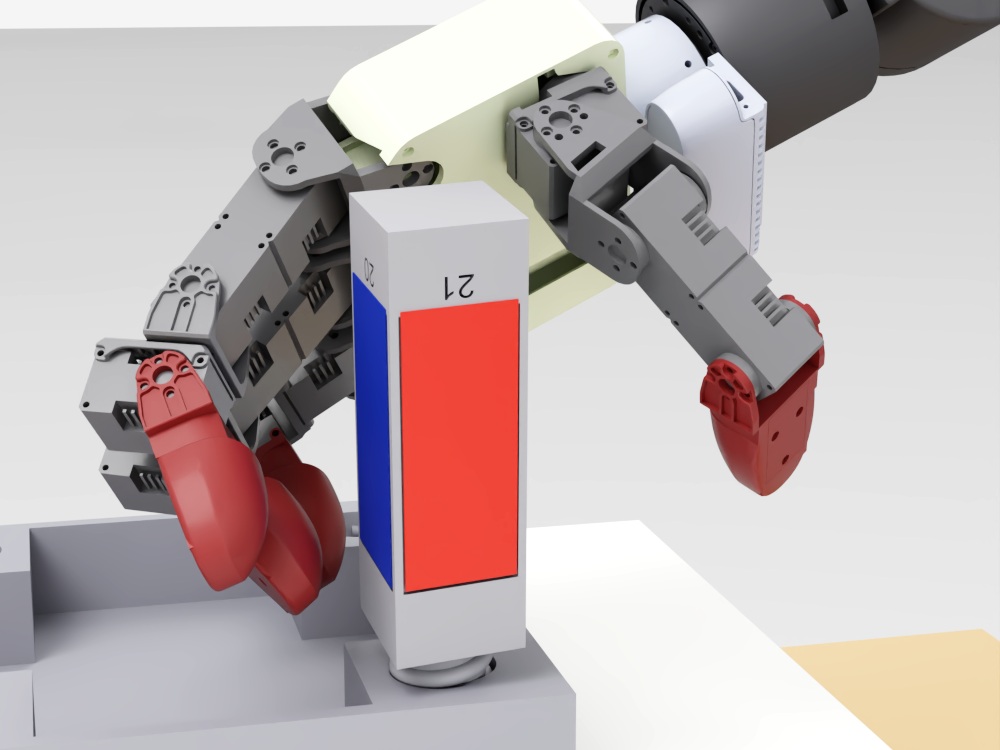}&\includegraphics[width=.238\textwidth]{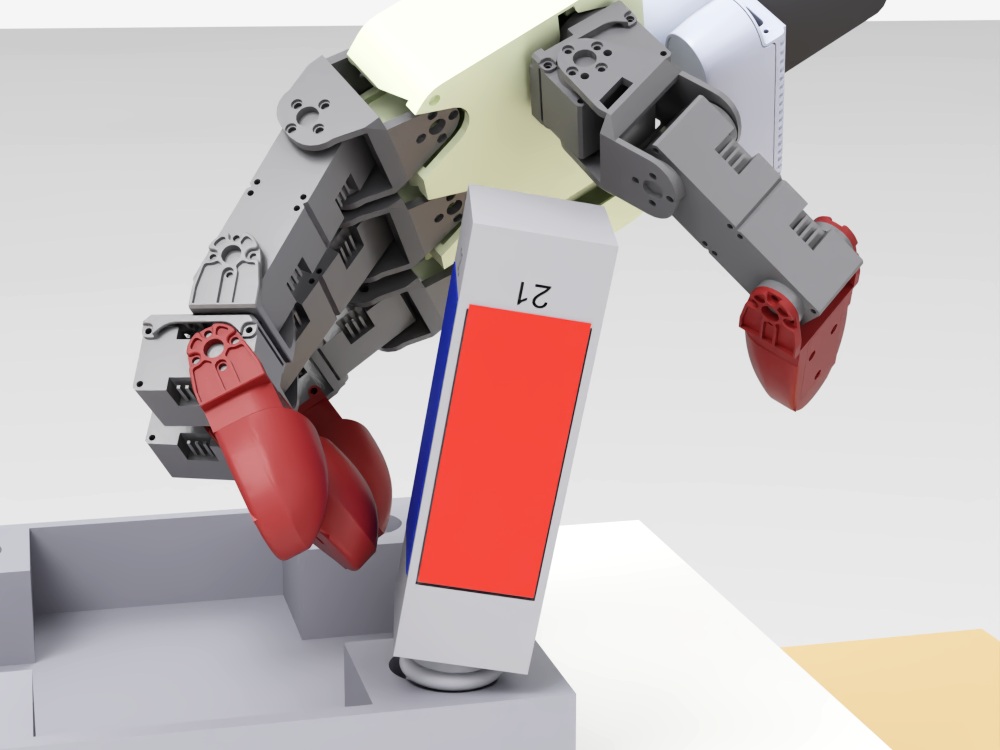}&\includegraphics[width=.238\textwidth]{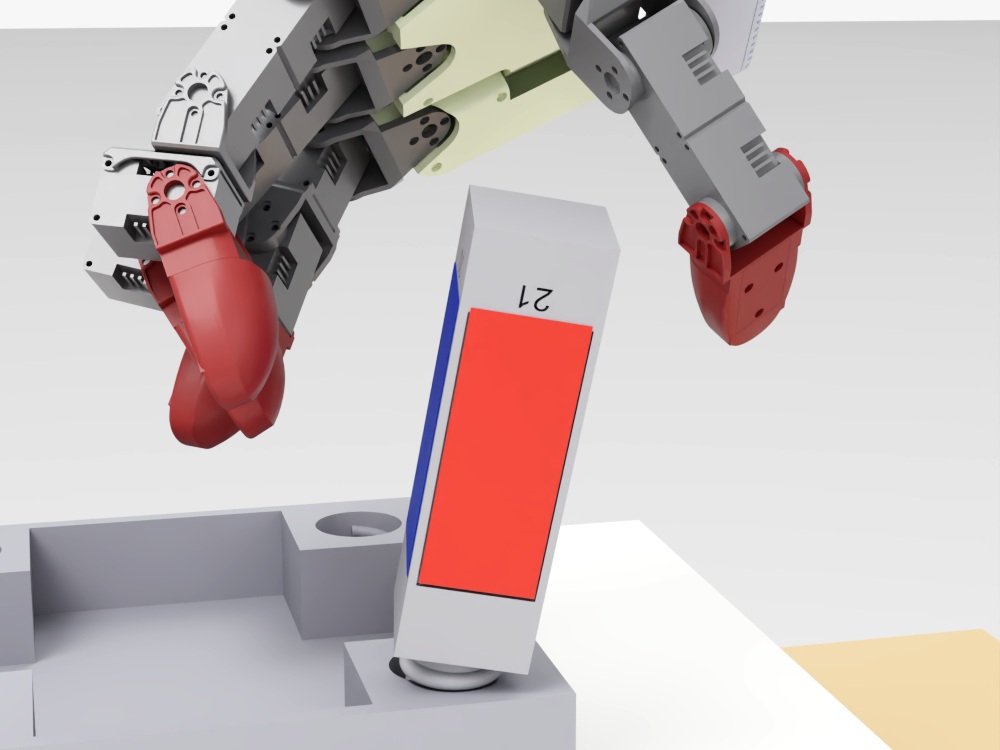}\\[-1pt]
\rotatebox{90}{\hspace{11mm}$v_7$}&\includegraphics[width=.238\textwidth]{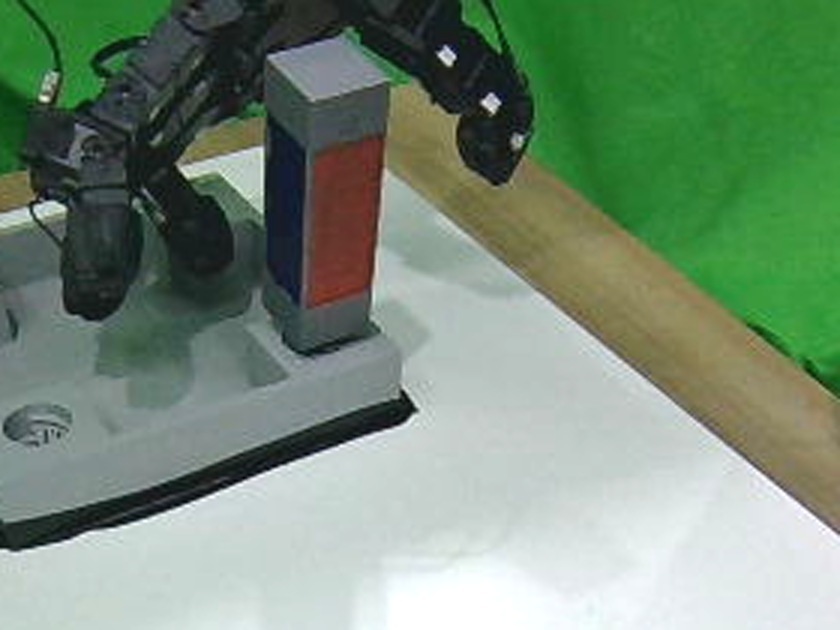}&\includegraphics[width=.238\textwidth]{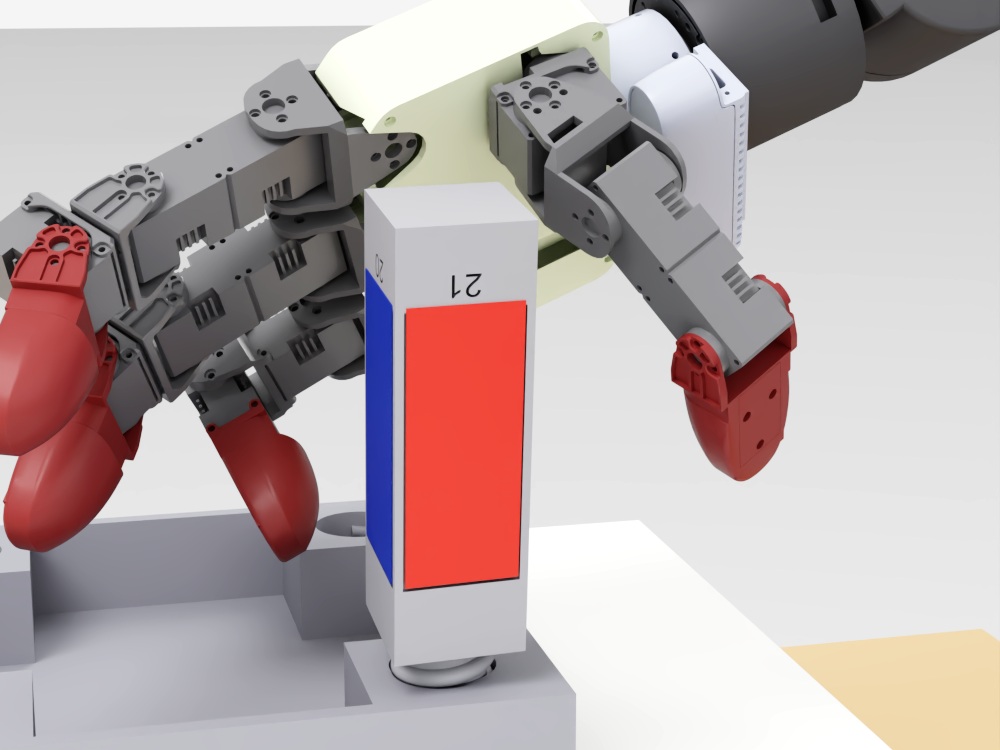}&\includegraphics[width=.238\textwidth]{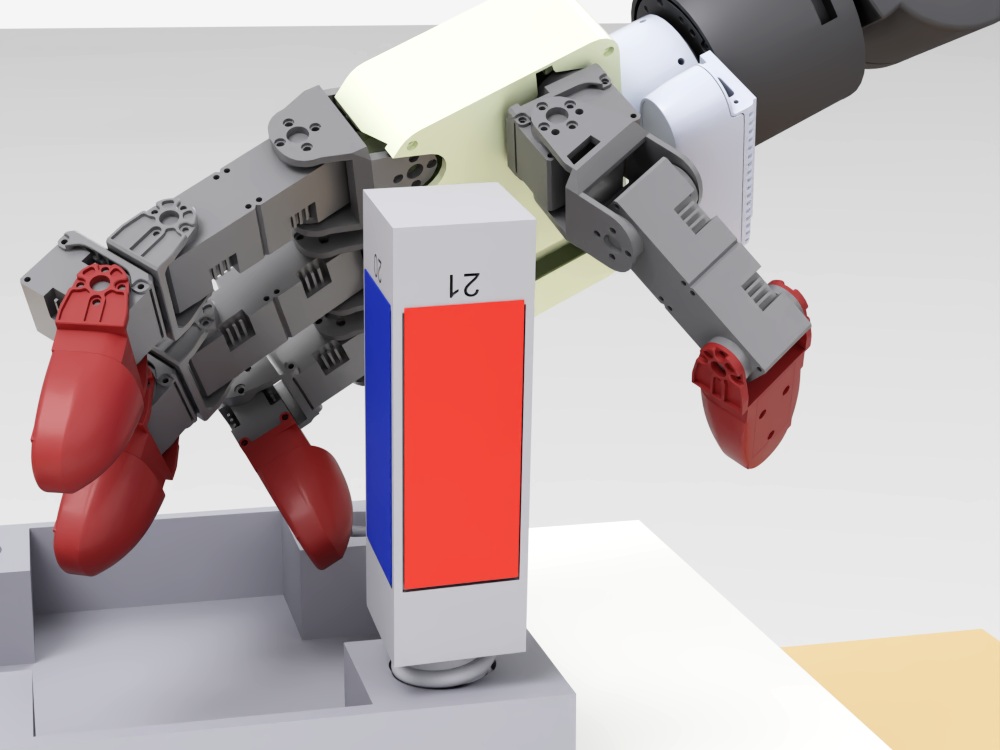}&\includegraphics[width=.238\textwidth]{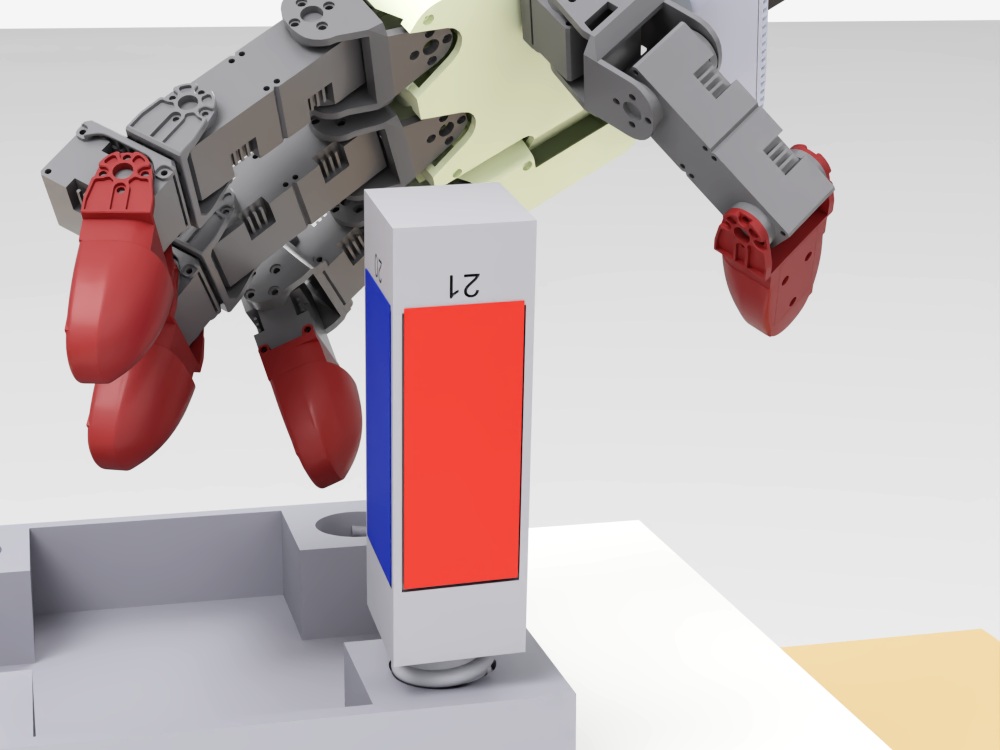}
\end{tabular}\end{minipage}\hfill
\begin{minipage}[c]{.255\textwidth}\centering\includegraphics[width=\linewidth]{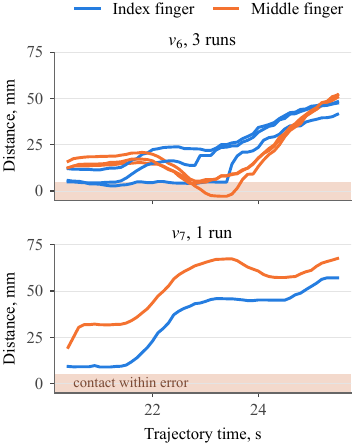}\end{minipage}
\caption{The retreat before and after the last edit. Left: camera images and reconstructions from measured joint angles and the fitted leg pose. In $v_6$ the curled middle finger drags the leg over as the hand rises; in $v_7$ the fingers open and the hand backs off first. Right: distance from the leg to the nearest point of the index and the middle finger, for the analyzed runs. In the shaded band, within about 5\,mm, contact cannot be told from calibration error.}
\label{fig:retreat}
\end{figure*}
The task is to pick up a table leg lying on a surface, insert its threaded end into a hole in the table top, and screw it in. The parts follow the geometry of~\cite{lum2026play2perfect}, scaled by 1.3 and 3-D printed: the leg is 162.5\,mm long with a 39\,mm square body, and the thread pitch is 12.19\,mm. The robot is a 7-DoF arm with a GX4M dexterous hand from the GEX platform~\cite{gex2026}, which has four fingers and 16 independently actuated joints. A fixed RGB-D camera with $640\times480$ pixels at 30\,Hz observes the scene, as Fig.~\ref{fig:setup} shows.

Before a trajectory is executed, a program checks it against the limits that define $\mathcal{C}$. All joints stay within their hardware range, the fingers move at no more than 1.5\,rad/s, and planned arm motions at no more than $15\dg$/s. The hand keeps a clearance of at least 4\,mm to the table part, and one edit may offset a finger joint by at most $5\dg$. The final trajectory meets all of these limits. The operator starts every run and can stop it at any time.

The source trajectory comes from three policies, which were trained in Isaac Lab~\cite{mittal2025isaaclab} with PPO~\cite{schulman2017ppo} in 4096 parallel environments: grasp and move to a pre-insertion pose, insert until the thread catches, and reposition the hand and screw. Table~\ref{tab:training} gives the settings and success rates.
\begin{table}[t]
\caption{Training of the source policies.}
\label{tab:training}
\centering\footnotesize\setlength{\tabcolsep}{4pt}
\begin{tabular}{@{}lL{53mm}@{}}
\toprule
Physics & Newton with MuJoCo Warp, 120\,Hz; policy at 30\,Hz\\
Environments & 4096, 16 steps per update\\
Actor & 81 inputs, 82 in stage 3; LSTM 256, then MLP 512--512--256; 23 outputs\\
Critic & MLP with privileged state, 209--210 inputs\\
PPO & 5 epochs, 4 minibatches, $\gamma=0.98$, $\lambda=0.95$, clip 0.2, adaptive learning rate from $5\cdot10^{-4}$\\
Randomization & Mass $\times$0.8--1.2, friction 0.1--0.3, observation and action noise\\
\midrule
Stage 1 & Grasp, lift, pre-insertion pose\\
Stage 2 & Insertion until the thread catches\\
Stage 3 & Reposition the hand, twist; 94.1\% alone\\
All stages & 208 of 256 episodes, 81.2\%\\
\bottomrule
\end{tabular}
\end{table}

The thread is simplified in simulation: a smooth peg rests on a small plate whose depth follows the rotation of the leg. The source trajectory is one successful rollout of 31.9\,s under nominal physics.

On the real robot, we first replayed the segment up to the pre-insertion pose at 11.2\,s and extended the task as each stage began to work. The LLM was Claude Opus 5.6, used as a coding agent. All runs were made in one session. The trajectory grew from 11.2\,s in $v_0$ to 51.9\,s in $v_7$, and its first 8.7\,s keep the RL motion throughout.

\subsection{Results on the Real Robot}
Table~\ref{tab:versions} lists the key iterations, and Fig.~\ref{fig:versions} shows one moment of each. The source trajectory grasped the leg in all five runs, so the work started with the insertion. In $v_2$ the thread end came down beside the hole, and none of the five runs succeeded. After the smooth carry of $v_3$, the leg stands upright, the thread end entered the hole in all four runs, and two runs completed the insertion. The shifted and deeper target of $v_4$ made the insertion succeed in three of three runs, and the hand could release the leg for the first time. In $v_5$ the hand began to twist, but it disturbed the leg on its way, and in one run the leg fell out of the hole. In $v_7$ the leg stays in the hole and is screwed in. This first complete run ended 2\,h\,24\,min after the first trial began. From the last run of one version to the next version it took only 5 to 15\,min, including the comment of the operator.

Fig.~\ref{fig:rotation} measures this progress. The green bands in the left panel mark the version in which each stage first worked. They move from left to right in the order of the task: grasp, alignment, insertion, and finally retreat and twist. The dots show how far the hand turned the leg by accident while it moved away. This disturbance was 7--$11\dg$ in $v_4$ and grew to 17--$29\dg$ in $v_6$, which overlapped motions to save time. In the analyzed run of $v_7$ it was below $1\dg$. The right panel shows the effect on the twist. With $v_5$ and $v_6$ the leg turned by at most $171\dg$ and $260\dg$. With $v_7$ it turned by $458\dg$ within about 15\,s and then stopped although the fingers kept moving, which indicates a tightened thread. The curve rises in steps, because the leg often advances by a quarter turn in one stroke and then rests for several finger cycles.

Fig.~\ref{fig:retreat} explains the decisive last edit. The operator said that the middle finger still knocked the leg over. The upper row shows $v_6$: the curled middle finger stays close to the leg while the hand rises, and the leg tilts with it. The curves on the right confirm this. In all three analyzed runs the middle finger came within 6\,mm of the leg between 22.3 and 23.7\,s, which is contact within the measurement error, and this is when the leg turned. The LLM therefore changed the order of the motion. In $v_7$, shown in the lower row, the index and middle fingers open first, and the hand backs off before it rises. Both fingers then stay more than 30\,mm away in the same interval, and the leg is not disturbed. Human judgment and measurement together thus found and removed a contact that lasts little more than one second in a motion of almost one minute.

\subsection{The Sim-to-Real Gap in Screwing}
The twist shows how large the gap can be. The 11.1\,s finger motion used in $v_5$ turns the leg by about $1030\dg$ in simulation, but only by 88--$171\dg$ on the robot. The LLM compared both motions and found the reason in the contacts: on the robot the middle finger presses closer to the leg axis, and the leg tilts instead of turning. The later edits moved the contacts and extended the twist to 20.2\,s, which was enough to complete the task although the simulated speed was not reached. The gap does not have to be closed in the simulator. It is sufficient to correct the trajectory until the task succeeds.

\section{Discussion}\label{sec:limits}
Sim-to-real transfer has been an open problem of robot learning for many years. RL in simulation can now produce long and complex dexterous motions, but the last step to the real robot still depends on expert tuning, on further rounds of randomization and training, or on large amounts of real data. COLD shows a different way through this problem. It accepts that the simulator is imperfect and corrects the behavior where the gap becomes visible, on the real robot.

The expensive part of this last step is the reasoning between a failed run and the next attempt: finding the moment of failure, measuring it, and computing a better motion. It used to require an experienced engineer for every correction. Our experiment shows that an LLM can do it within minutes from raw recordings, and a better LLM improves the loop without any change to the robot or the policy. We therefore see LLMs as a promising route to sim-to-real transfer in long-horizon dexterous manipulation, and this work as a first demonstration that the route can be followed to the end of a real task.

The evidence so far covers one task, one object, one operator, and one session. The final trajectory has a single complete run, and one more run was excluded, so no success rate can be given. The versions were compared in sequence with few runs, some of them excluded by the operator, and we did not compare against retraining, residual learning, or manual editing by an expert. The trajectory is replayed open loop, and all measurements come from a single camera with a calibration error of about 5\,mm. More tasks, at least 20 runs per condition, and feedback during execution are the next steps. The corrected trajectories can also return to training as references, which would close the loop between the real robot and simulation.

\section{Conclusion}
RL can learn impressive dexterous skills in simulation, but bringing them to a real robot remains difficult, above all in long-horizon tasks, where a small error in one stage makes all later stages fail. We presented COLD, which solves this problem where it appears, on the real robot. A person says in one or two sentences what went wrong, and an LLM finds the cause in the recordings and corrects the trajectory, without retraining the policy. With a 7-DoF arm and a 16-DoF hand, seven such corrections turned a trajectory that only grasped and carried a table leg into the complete 52\,s assembly, in which the robot grasps, aligns, inserts, releases, and screws. Insertion improved from 0/5 to 3/3 runs, and the first complete run followed only 2\,h\,24\,min after the first trial. The gap between simulation and reality was thus described in everyday language, measured by an LLM, and removed step by step within hours. This opens a new path for sim-to-real transfer: simulation provides the skill, a person provides the judgment, and an LLM turns both into motion that works in the real world. We believe that this path can bring many more long-horizon dexterous skills from simulation to real robots.

\section*{Acknowledgment}
Claude Opus 5.6 by Anthropic was used as the LLM in the proposed loop, to write the analysis code, and to draft the text and figures of this manuscript in all sections.

\bibliographystyle{IEEEtran}
\bibliography{references}
\end{document}